\documentclass{article} 
\newif\ifarxivversion
\ifdefined\iclrsubmission
  \arxivversionfalse
\else
  \arxivversiontrue
\fi

\PassOptionsToPackage{table}{xcolor}
\usepackage{iclr2027_conference,times}

\usepackage{hyperref}
\hypersetup{hidelinks}
\usepackage{url}

\usepackage[utf8]{inputenc}
\usepackage[T1]{fontenc}
\usepackage{microtype}
\usepackage{xspace}
\usepackage{graphicx}
\usepackage{placeins}
\usepackage{amsmath,amssymb}
\usepackage{booktabs}
\usepackage{tabularx}
\usepackage{makecell}
\usepackage{array}
\usepackage{multirow}
\usepackage{pifont}
\usepackage{xcolor}

\definecolor{oursblue}{HTML}{EAF2FF}
\definecolor{yesgreen}{HTML}{16845B}
\definecolor{partialorange}{HTML}{C67A00}
\definecolor{nored}{HTML}{B64040}
\definecolor{linkblue}{HTML}{1F5FAE}

\newcommand{\yes}{\textcolor{yesgreen}{\ding{51}}}
\newcommand{\partialcap}{%
  \textcolor{partialorange}{\raisebox{0.12ex}{\scriptsize$\blacklozenge$}}%
}
\newcommand{\no}{\textcolor{nored}{\ding{55}}}

\title{OS-Native Agents: Autonomous Task\\ Management in the Dynamic Mobile World}

\author{
\begin{minipage}{0.96\textwidth}
\raggedright
\textbf{Qiming Zhu}$^{1}$ \hspace{0.8em}
\textbf{Shunian Chen}$^{1}$ \hspace{0.8em}
\textbf{Wentao Ge}$^{1}$ \hspace{0.8em}
\textbf{Zhengyang Tang}$^{1}$ \\
\textbf{Xiaoguang Li}$^{2}$ \hspace{0.8em}
\textbf{Pinjia He}$^{1}$ \hspace{0.8em}
\textbf{Benyou Wang}$^{1}$ \\[0.8em]
$^{1}$The Chinese University of Hong Kong, Shenzhen \\
$^{2}$Independent Researcher
\ifarxivversion
\\[0.6em]
{\normalfont\small
Project page: \href{https://qiming-zhu.github.io/OSNativeAgent-trajectories/}{\textcolor{linkblue}{\texttt{qiming-zhu.github.io/OSNativeAgent-trajectories}}}\\
Code: \href{https://github.com/FreedomIntelligence/OSNativeAgent}{\textcolor{linkblue}{\texttt{github.com/FreedomIntelligence/OSNativeAgent}}}}
\fi
\end{minipage}
}

\ifarxivversion
  \iclrfinalcopy
\fi

\begin{document}

\maketitle
\ifarxivversion
  \lhead{Accepted as a conference paper at ICLR 2027}
\fi

\begin{abstract}

Mobile agents can perform an increasingly broad range of tasks on behalf of
users. Yet the mobile world continues to change after an agent has acted:
application and system states evolve, new information arrives, and users
revise their plans. In conventional mobile interaction, the operating system
(OS) delivers relevant changes and governs access to device resources, while
users decide which ongoing tasks require attention and how to respond across
applications. Autonomous task management delegates this coordination to the
agent, which requires OS support across interactions: timely access to
relevant changes, efficient cross-application capabilities, and execution
under user authorization. We therefore introduce OS-native agents, which are
recognized by the operating system and integrated into its native state,
capability, and trust mechanisms. An OS-native agent receives changes as they
happen, routes each change to the task it concerns, and acts through native
interfaces under the OS's permission checks until the task ends. We realize
OS-native agents on Android and introduce DynamicWorld, a benchmark for
managing multiple ongoing tasks on a shared Android phone while applications,
system state, and user requests change over time. With GPT-5.4, our agent
completes 78.4\% of tasks over three runs, against 47.0\% for the GUI agent
MobileClaw, while using 51.1\% fewer model calls.

\end{abstract}

\section{Introduction}
\label{sec:intro}

Mobile agents can now carry out instructions
efficiently~\citep{androidworld,phoneharness,cai2026palmclawnativeondeviceagent},
but the world keeps changing after an agent completes an instruction. For
example, a user books a trip; then the flight is delayed, and the ride and the
meeting must change. The user spends much effort handling such changes,
remembering which tasks are still open, and sending the agent new
instructions. The number of tasks a user can hand off is therefore still bounded
by their attention. Autonomous task management moves this work to the agent:
the user states the goal once, and the agent manages the task over its full
lifecycle.

\begin{figure}[!tb]
  \centering
  \includegraphics[width=\linewidth]{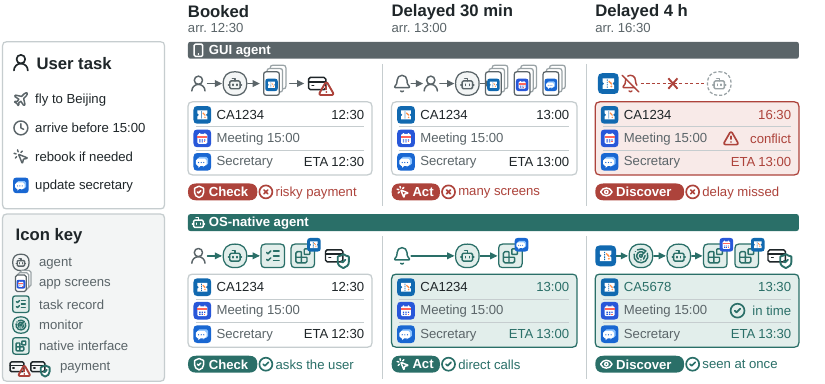}
  \caption{\textbf{A GUI agent and an OS-native agent handling the same trip.}
  The user asks the agent to fly to Beijing, arrive before 15:00, rebook if
  needed, and keep the secretary updated. The columns show the first booking,
  a 30-minute delay, and a 4-hour delay. The GUI agent (top) pays without a
  check, works through many screens, and misses the 4-hour delay (red tags);
  the OS-native agent (bottom) asks the user before paying, calls app
  functions directly, and sees the delay at once (teal tags).}
  \label{fig:overall}
\end{figure}

Current mobile agents struggle to manage a task's lifecycle on their own. GUI
agents such as MobileClaw~\citep{mobileclaw} keep memory and check their tasks
on a schedule, but they read each change from the screen and
search app pages for the affected booking or order. They repeat these steps for
every change, and no check outside the model tells whether a tap stays within
what the user allowed, as the upper half of Figure~\ref{fig:overall} shows. Agents that read system state and call APIs,
such as PhoneHarness~\citep{phoneharness} and AOHP~\citep{aohp}, make each
request faster and safer. However, when a change arrives, no mechanism routes it
to the task it concerns.

Autonomous task management requires native support from the operating system
(OS). The agent takes over four jobs the user did between instructions: watching
for changes, operating the phone, checking whether each action is allowed, and
remembering the task. It must therefore be \emph{proactive}, acting when a
change concerns a task; \emph{efficient}, keeping down the cost of watching
for changes and acting on them again and again; \emph{controlled}, staying
within what the user allowed for each task; and \emph{persistent}, keeping
each task until it ends. The OS already provides the
mechanisms behind these capabilities to apps: it stores their data and wakes
them on schedule, delivers app and system changes as events, exposes app
operations through interfaces, and checks every call against permissions from
outside the caller.

We therefore introduce \emph{OS-native agents}, which are recognized by the
operating system and integrated into its native state, capability, and trust
mechanisms. With this native support, an OS-native agent receives changes as
they happen, routes each change to the task it concerns, and acts through
native interfaces under the OS's permission checks, managing each task
autonomously until it ends.

We build DynamicWorld to evaluate agents across the full task lifecycle.
Existing mobile benchmarks focus on completing a single request. In contrast,
DynamicWorld runs related tasks on one phone with simulated apps and changes
the time, the app state, and the user's instructions during execution. In addition,
it checks each requirement in the period when it applies.

Our contributions are:
\begin{itemize}
\item We introduce OS-native agents for autonomous task management
and realize them on Android. The agent ties the OS's events, app
interfaces, and permission checks to each task and manages tasks autonomously
through these native mechanisms.
\item We introduce DynamicWorld, a
benchmark of 88 tasks across 16 scenarios in which four to six
tasks share one Android environment. Application, system, time, and user
changes require agents to revise, keep, or stop earlier work.
\item We evaluate complete agent systems with GPT-5.4, GPT-5.4-mini, and
Gemini 3.5 Flash. With GPT-5.4, our agent
achieves 78.4\% task success over three runs, compared with 47.0\% for
MobileClaw and 21.2\% for MobileWorld, while using 51.1\% fewer model calls
than MobileClaw.
\end{itemize}

\section{From User Coordination to Autonomous Task Management}
\label{sec:task-lifecycles}

An instruction is done once its steps succeed, but the goal behind it often is
not. A user who has booked an airport ride still has to follow the flight,
because a delay can make the ride wrong even though the booking succeeded.
After the first execution, the user still decides when to act again, which
earlier arrangements a change affects, which results still hold and should be
kept, and when the matter is over. In autonomous task management, the user
hands these decisions to the agent together with the goal and stops watching.
The agent keeps the task open until the goal is met or the user cancels it.

\begin{table}[t]
\centering
\caption{\textbf{What existing mobile agents take from the OS.} Columns are
grouped by the requirements of Section~\ref{sec:delegation-requirements} and
defined in Appendix~\ref{app:table1-columns}. \yes: provided; \partialcap:
partial; \no: not provided or not specified by the source.}
\label{tab:integration}
\footnotesize
\setlength{\tabcolsep}{0pt}
\renewcommand{\arraystretch}{1.05}
\begin{tabular*}{\linewidth}{@{}l@{\extracolsep{\fill}}cc ccc cc cc@{}}
\toprule
& \multicolumn{2}{c}{\textbf{Proactive}}
& \multicolumn{3}{c}{\textbf{Efficient}}
& \multicolumn{2}{c}{\textbf{Controlled}} & \multicolumn{2}{c}{\textbf{Persistent}} \\
\cmidrule(lr){2-3}\cmidrule(lr){4-6}\cmidrule(lr){7-8}\cmidrule(l){9-10}
\textbf{System}
& \makecell{\scriptsize Heartbeat} & \makecell{\scriptsize Event\\\scriptsize monitors} & \makecell{\scriptsize OS\\\scriptsize state} & \makecell{\scriptsize App\\\scriptsize records} & \makecell{\scriptsize App\\\scriptsize functions} & \makecell{\scriptsize Permission\\\scriptsize protection} & \makecell{\scriptsize Privacy\\\scriptsize protection} & \makecell{\scriptsize Cross-session\\\scriptsize memory} & \makecell{\scriptsize Task\\\scriptsize routing} \\
\midrule
MobileWorld GUI \citep{mobileworld} & \no & \no & \no & \no & \partialcap & \no & \no & \no & \no \\
AutoDroid \citep{autodroid} & \no & \no & \no & \no & \no & \no & \yes & \partialcap & \no \\
MobileClaw \citep{mobileclaw} & \yes & \no & \no & \partialcap & \no & \no & \no & \yes & \no \\
PhoneHarness \citep{phoneharness} & \no & \no & \yes & \partialcap & \yes & \no & \no & \no & \no \\
PalmClaw \citep{cai2026palmclawnativeondeviceagent} & \yes & \no & \yes & \partialcap & \yes & \yes & \no & \yes & \no \\
AOHP \citep{aohp} & \yes & \partialcap & \yes & \yes & \yes & \yes & \yes & \yes & \no \\
\rowcolor{oursblue}
\textbf{OS-native agent} & \yes & \yes & \yes & \yes & \yes & \yes & \yes & \yes & \yes \\
\bottomrule
\end{tabular*}
\end{table}

\subsection{What Autonomous Task Management Requires}
\label{sec:delegation-requirements}

Consider the trip in Figure~\ref{fig:overall}. The user asks the agent to
arrange a trip that reaches Beijing before 15:00, rebook if needed, and keep
their secretary informed. The agent books flight CA1234 and messages the secretary; hours later
the flight is delayed by four hours. The user can no longer make the meeting,
and the arrival time the secretary has is out of date. Similar responsibilities arise when an agent
watches for a price drop or keeps a calendar entry consistent with later
confirmations and cancellations.

\textbf{Proactive.} The agent must notice changes as they happen, rather than
wait for the user to point them out; otherwise the user is back to watching the
trip. It must also tell which changes call for action: the four-hour delay
calls for action on the trip, while the secretary's later acknowledgment calls
for none.

\textbf{Efficient.} A user may keep several tasks open for days while the
apps continue to change. Through a GUI, even a small
update may require the agent to reopen several pages, find the same booking,
and inspect screenshots to verify the result. These steps consume model calls
and context, and their costs accumulate across tasks and changes. Efficient
follow-up therefore requires the agent to act on the relevant records without
navigating app pages again and again.

\textbf{Controlled.} Follow-up steps happen under conditions that the user has
not seen. Permission to manage the trip is not permission for any extra
payment, and a message from the airline offering a paid upgrade does not widen
what the user allowed. The agent must stay within the constraints the user set for this
trip and bring any step beyond them back to the user. These constraints must also be
checked outside the model, because a message such as the upgrade offer can
mislead the model. Once the trip is closed, nothing more is allowed.

\textbf{Persistent.} The user gives no new instruction after the first
booking, yet the goal and the follow-up duties remain: arrive before 15:00 and
keep the secretary informed. The agent must also keep the task's current
state, such as the booked flight and what the secretary was told, update it
as things change, and follow any later change the user makes to the goal. The task must end at the right time: once the trip is over or the
user cancels it, a later message must not restart it.

\subsection{How Existing Agents Meet These Requirements}
\label{sec:without-os}
\label{sec:existing-agents}

Existing agents use some of the OS's mechanisms, as
Table~\ref{tab:integration} shows. MobileWorld and AutoDroid read state and
operate apps through the screen. MobileClaw adds memory and scheduled checks,
so it can keep a task and resume it later. Once it resumes, however, it must
read the updated state, locate the booking, and verify the result through app
screens. These steps add model calls to every follow-up, as the red tags in
Figure~\ref{fig:overall} show, and no check outside the model can tell
whether a tap stays within what the user allowed. A structured call names the
operation and its arguments directly, so it needs fewer steps, and it can
be checked outside the model before it runs.

PhoneHarness and PalmClaw read system state and call APIs, which makes each
request faster, and PalmClaw also checks permissions and schedules work. AOHP
comes closest. It modifies the Android framework so that the agent reads
native state, calls APIs, subscribes to buffered events, and runs under
permission and privacy checks. These systems apply the mechanisms to a request while the
agent handles it. Autonomous task management applies them to a task until
the task ends: each change must be routed to the task it concerns, and that
task must revise what it arranged earlier. The column \emph{Task routing}
marks this step, and no existing system provides it.

\section{OS-Native Agents}
\label{sec:os-native-agent}

An \emph{OS-native agent} is an agent recognized by the operating system and
integrated into its native state, capability, and trust mechanisms. The OS
provides system-level interfaces through which the agent observes runtime
application and system state, discovers and composes structured capabilities
exposed by applications and system services, and executes actions across apps
and services under OS-enforced identity, authorization, and audit controls.

\begin{figure}[!tb]
  \centering
  \includegraphics[width=\linewidth]{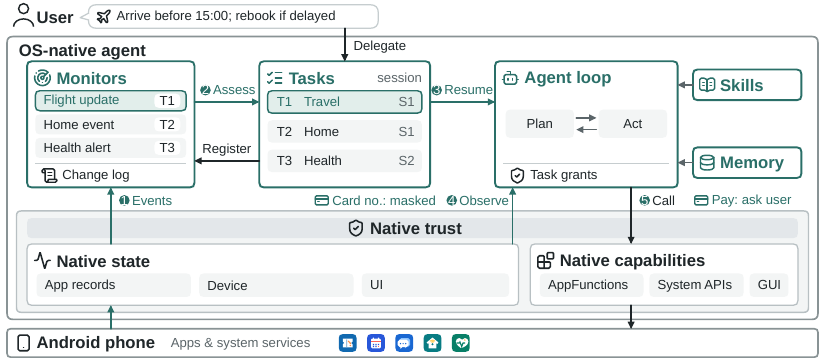}
  \caption{\textbf{OS-native agent.} The OS (grey) delivers changes, runs
  operations, and checks calls; the agent (teal) keeps each task and ties
  these mechanisms to it. Steps 1--5 follow the flight delay of
  Figure~\ref{fig:overall}, as Section~\ref{sec:os-native-agent} describes.}
  \label{fig:os-native-overview}
\end{figure}

An OS-native agent is expected to manage each task autonomously over its
whole lifecycle while the phone keeps changing.
Figure~\ref{fig:os-native-overview} shows this for the trip. When the user
hands over the task, the OS-native agent records the user's goal and
constraints, the progress so far, and the app records involved.
The agent makes the first arrangements through native capabilities, registers
monitors for the changes the trip depends on, such as updates to the booked
flight, and stops running the model. When the flight is delayed, the OS
delivers the update to the trip's monitor (1), a short model call assesses
what it means for the trip (2), and the agent resumes the trip in a session
built from its record (3). The agent reads the booking from native state (4)
and rebooks through a native call that the OS checks and, for the payment,
confirms with the user (5). The result goes back to the record, and the trip
waits for the next change until the goal is met and the agent closes it.

\subsection{Perceiving Real-Time State and Acting}
\label{sec:waking}
\label{sec:system-components}

The agent leaves the watching to the OS and runs the model only when a change
reaches a task.

\textbf{Monitors.} For each task, the agent registers monitors for the
events that the task depends on, such as updates from the airline and messages
from the secretary, and sets alarms for conditions that no app reports. The OS
already delivers such changes as they happen: it passes on app notifications
and app events, reports changes in device state such as location and battery,
and fires alarms at set times. The task then waits with no model running, and
a relevant change reaches it as soon as the OS sees it, where checking app
screens on a schedule would waste model calls or find the change late.

\textbf{Event assessment.} The phone produces far more events than any task
needs. When a monitored event reaches a task, a short model call reads it
against the task's record and decides whether to ignore it, keep it in the
record, or act on it. Most events end with one short call, and only
a change that needs action, such as the flight delay, resumes the task.

\textbf{Change log.} The agent keeps every event in a log, including events
that no task monitors, because many events mean little alone but matter later:
a confirmation means little without the earlier message that proposed the
time. A log
entry never wakes a task, but a woken task reads what happened while it
waited, and later assessments can draw on earlier events from other apps.

\subsection{Managing Tasks Through System Interfaces}
\label{sec:acting}

The agent reads and changes app records through the interfaces that apps and
system services expose.

\textbf{Native operations.} Every follow-up reads and changes the same app
records again, and the cost of reaching them through app screens adds up over
many changes. Apps and system services already expose these operations through
the OS: apps offer functions such as changing a flight, and system services
offer the calendar, contacts, messages, and files, all with typed arguments and
results. The agent calls these functions directly. It reads the booking,
rebooks it, and messages the secretary in a few calls, without opening pages
or reading screenshots, and each result states what changed. This saving
repeats with every change of every task. Where an app offers no function for a
step, the agent operates its screen for that step only and returns to
functions for the next.

\subsection{Protecting Privacy and Blocking Unauthorized Actions}
\label{sec:checking}

The agent's actions are checked outside the model, at the point where each
call runs.

\textbf{OS checks.} The agent runs under its own identity, and the OS checks
each of its calls against permissions, as it does for any app. Payments and
messages also need the user's confirmation on a trusted dialog that the agent
cannot answer for the user, so a misleading message, such as an airline's
offer of a paid upgrade, cannot make the agent pay on its own.

\textbf{Task grants.} The OS knows what the agent may access, but not what the
user allowed for this task: permission to manage the trip does not cover the
paid upgrade. Outside the model, the agent therefore lets a call that only
reads proceed and holds any call that changes something until a grant for
this task covers it or the user approves it once (Appendix~\ref{app:agent-implementation}).
Grants come only from the user, which keeps the model from approving its own
calls, and closing a task revokes its grants.

\textbf{On-device private data.} The agent reads every notification in the
background, including one-time codes and messages that the user never opened,
and the model runs on a remote server. The model therefore sees which fields a
form needs but not the private values: it names the card-number field, and the
device fills in the number from the user's profile. Private values in
notifications, such as one-time codes, are redacted before they reach the
model.

\subsection{Retaining User Intent and Tasks}
\label{sec:keeping}
\label{sec:os-native-agent-loop}

The agent keeps each task over its whole lifecycle, from the moment the user
hands it over until it closes.

\textbf{Task records.} The agent keeps each task as a record of the user's
goal and constraints, the progress so far, and the app records involved, such
as the booking and the thread with the secretary. A task lasts longer than any
model session, and in one long conversation its context would grow with every
change and mix with the user's other tasks. When the user changes
the goal, for example from arriving before 15:00 to arriving before 14:00, the
record keeps the new goal together with the user's own words.

\textbf{Task routing.} The same message can matter to one of the user's tasks
and not to another. The agent routes each change to the task it concerns,
through the monitors it matched or, for a user message, the task it refers
to, and the other tasks continue undisturbed. When the task resumes, the
task's record takes the place of its earlier steps, so the context stays
small however many changes the task has seen.

\textbf{Closing.} A task that stays open keeps its monitors and grants, and a
late confirmation could restart work that the user considers done. When the
goal is met or the user cancels, the agent closes the task, removes its monitors,
and revokes its grants. Later events then no longer reach
the task.

\section{DynamicWorld Benchmark}
\label{sec:osdynamicworld}

\begin{figure}[!tb]
\centering
\includegraphics[width=\linewidth]{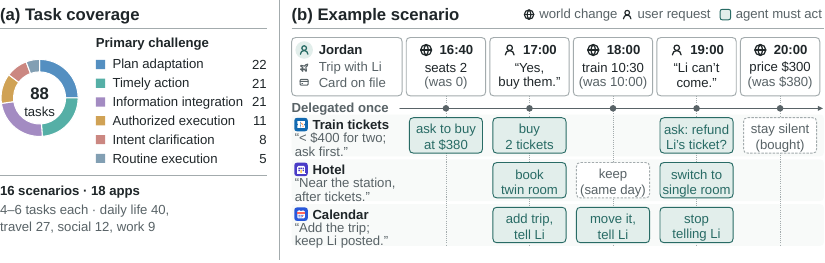}
\caption{\textbf{DynamicWorld tasks and an example scenario.}
(a) Primary challenges of the 88 tasks and their domains. (b) An example
scenario: a user gives three related trip tasks once, and app state, system
state, and the user's requests then change along a fixed timeline (new values,
old ones in parentheses). One change can
require several tasks to act, the agent asks before spending, and some changes
require no action (dashed). The 18 applications are listed in
Appendix~\ref{app:environment-construction}.}
\label{fig:dynamicworld-lifecycles}
\end{figure}

Each DynamicWorld scenario gives one user's related tasks once, on one phone,
and then changes the apps, the system, the time, and the user's requests along
a fixed timeline. An agent succeeds on a task only if it meets every
requirement of the task in the period when that requirement applies, from the
first delivery to the last change. A benchmark for autonomous task management
should test the work that the user hands over: noticing changes, revising
earlier arrangements, staying within the user's constraints, and stopping when the
task ends. Existing mobile benchmarks mostly check whether a single request is
completed from a fixed starting state, as Table~\ref{tab:benchmark-scope} in
Appendix~\ref{app:benchmark-validation} shows, and they cannot expose failures
that appear only after the request: a delay noticed too late, a booking
changed in the wrong record, a payment made without authority, or a reminder
sent after the user said stop. Four design principles address these gaps.

\subsection{Design Principles}
\label{sec:benchmark-principles}
\label{sec:dynamicworld-setting}

\textbf{Concurrent related tasks.} A user's tasks overlap in daily life: a
pickup calendar entry and a driver message refer to the same flight, so one
change can matter to several tasks in different ways. Existing benchmarks
evaluate each task on its own and never test whether an agent applies one
change to every task it touches without disturbing the others. Each scenario therefore places four to six
related tasks over common records, and 23 events each affect two to four tasks
at once.

\textbf{Changes after the request.} A task needs management only when the
world changes after the request, and these changes are what the user would
otherwise watch for. Most mobile benchmarks keep the phone unchanged during a
run, so an agent never has to notice a change or decide what it means for
earlier work. In DynamicWorld, application updates invalidate bookings or make
items available, device conditions change what is feasible, time opens and
closes opportunities, and user messages revise or withdraw tasks. Distractors,
such as stale confirmations and unofficial reports, test which facts count and
for which task.

\textbf{Lifecycle checks.} For the user, a reminder sent after the event or a
purchase made after the request was withdrawn is a failure, even if the phone
ends in the right state. Checks on the final state miss such failures, because
a later action may overwrite them. Each requirement, from delivery through revision,
preservation, and stopping, is therefore checked within the period in which it
applies. The suite contains 540 task-stage checks (median four per task), 459
of them after the initial request, extending state-based and temporal
verification~\citep{androidworld,appworld,toolsandbox,gaia2} across the task
lifecycle.

\textbf{Dual-interface apps.} Phones are starting to let agents call app
operations directly: Android lets apps expose their operations as
functions~\citep{androidappfunctions}, while most apps are still used through
their screens. A benchmark should therefore admit both GUI agents and
OS-native agents, and a comparison is fair only if both act on the same world
and are judged on the same outcomes. Every application exposes GUI pages and AppFunctions over the same
records under the same business rules. AppFunction schemas follow published
Skill and API references of real services, such as Variflight, AMap, and DiDi.
Every task can be completed through either interface, and every system is
scored on those records rather than on the interface it used.

\subsection{Environment and Task Construction}
\label{sec:dynamic-android-environment}
\label{sec:task-management-scenarios}
\label{sec:scenario-construction}

\textbf{Applications.} Live services cannot replay the same flight delay for
every system, and acting on them would book real tickets and spend real money.
Replaying the same changes requires control over business state and the events
that alter it. The environment therefore contains 18 functional Android
applications: 16 local implementations, four of them adapted from
PhoneWorld~\citep{phoneworld}, and the system Files and Photos apps. Their
pages and operations are modeled on real applications and published Skills,
and their records keep persistent identities under business rules. Controlled
events update these records and device conditions, which become observable
through pages, AppFunctions, and notifications.

\textbf{Tasks.} Tasks should reflect what people actually hand to an agent. A
questionnaire collected daily activities and commonly used
applications from 10 users. From these activities, the authors define each
task by hand, with a goal, completion conditions, an authorization, and
ongoing responsibilities. Appendix~\ref{app:task-construction} gives
examples.

\textbf{Task overview.} DynamicWorld contains 88 tasks in 16 scenarios, with
four to six tasks per scenario on 18 applications. Of the 88 tasks, 69 receive
at least one change after delegation. Each task is labeled with one primary
challenge: timely action (21), plan adaptation (22), information integration
(21), authorized execution (11), intent clarification (8), and routine
execution (5); Appendix~\ref{app:task-construction} defines each. The labels
name the main difficulty of a task rather than exclusive types, and a single scenario such as
the trip in Figure~\ref{fig:dynamicworld-lifecycles}b combines several of
them.

\textbf{Quality checks.} A single mismatch, such as an event that contradicts
the initial records, would make a task unsolvable or its score wrong. Each
scenario is therefore generated as a whole: programs fix amounts, times, and
object relationships, and a construction agent composes the records, user
messages, events, and rubrics around the same facts. Reference executions through both
the GUI and AppFunctions confirm that every task can be completed through
either interface within its windows. Reviewers checked each task's
requirements, changes, and rubric, and 85 of the 88 rubrics passed without
revision.

\subsection{Execution and Evaluation}
\label{sec:lifecycle-evaluation}
\label{sec:benchmark-protocol}

\textbf{Execution.} Each run starts from the same
phone state and replays the same timeline of changes, and the agent sees only
what the phone exposes, never evaluator state. A user who hands over a task is away most
of the time but still answers when the agent asks. Scripted requests therefore
arrive as user messages, and an LLM-simulated user answers from role-specific
facts, so every system meets the same user
(Appendix~\ref{app:execution-protocol}).

\textbf{Scoring.} Each rubric ties a requirement to objects, conditions, and a
time window, and is checked against recorded evidence: application records,
delivered artifacts, and action histories. Programs check structured
conditions, and GPT-5.6 Terra judges open-ended content against the rubric. A
task succeeds when all its requirements hold within their windows. Two
annotators independently checked 100 sampled judge decisions; they agreed with
the judge on 97 and 96 of them and with each other on 99 (Cohen's
$\kappa = 0.85$), as Appendix~\ref{app:evaluation-validation} details.

\section{Evaluation}
\label{sec:evaluation}

We first compare complete systems with three models
(Section~\ref{sec:rq-overall}), then remove the OS support for one property
at a time (Section~\ref{sec:ablations}), and finally follow individual tasks
(Section~\ref{sec:case-studies}).

\begin{table}[!tb]
  \centering
  \caption{\textbf{Task success (\%) and resource use on DynamicWorld.}
  Success is the mean over three runs, by primary challenge with task counts
  in parentheses; Overall also gives the standard deviation. Calls, tokens,
  and user requests are means per scenario.}
  \label{tab:dynamicworld-main}
  \footnotesize
  \setlength{\tabcolsep}{3.2pt}
  \renewcommand{\arraystretch}{1.1}
  \begin{tabularx}{\textwidth}{@{}Xrrrrrrrrrr@{}}
  \toprule
  \textbf{System} & \makecell{\textbf{Overall}\\(88)} &
  \makecell{Timely\\action\\(21)} & \makecell{Plan\\adapt.\\(22)} &
  \makecell{Routine\\exec.\\(5)} & \makecell{Auth.\\exec.\\(11)} &
  \makecell{Intent\\clarif.\\(8)} & \makecell{Info.\\integr.\\(21)} &
  Calls & Tokens & \makecell{User\\req.} \\
  \midrule
  \multicolumn{11}{@{}l}{\textbf{GPT-5.4}} \\
  MobileWorld & 21.2\,{\scriptsize$\pm$2.9} & 20.6 & 15.2 & 40.0 & 21.2 & 41.7 & 15.9 & 103 & 1.5M & 1.72 \\
  MobileClaw & 47.0\,{\scriptsize$\pm$5.7} & 49.2 & 57.6 & 40.0 & 45.5 & 25.0 & 44.4 & 291 & 3.4M & 2.29 \\
  \rowcolor{oursblue}
  OS-native & \textbf{78.4}\,{\scriptsize$\pm$3.0} & \textbf{88.9} & \textbf{83.3} & \textbf{80.0} & \textbf{81.8} & \textbf{75.0} & \textbf{61.9} & 142 & 2.5M & 1.63 \\
  \addlinespace[3pt]
  \multicolumn{11}{@{}l}{\textbf{GPT-5.4-mini}} \\
  MobileWorld & 4.5\,{\scriptsize$\pm$2.3} & 4.8 & 0.0 & 20.0 & 6.1 & 16.7 & 0.0 & 61 & 0.8M & 1.12 \\
  MobileClaw & 17.0\,{\scriptsize$\pm$3.4} & 20.6 & 22.7 & 26.7 & 9.1 & 12.5 & 11.1 & 197 & 1.7M & 2.71 \\
  \rowcolor{oursblue}
  OS-native & \textbf{36.7}\,{\scriptsize$\pm$5.7} & \textbf{46.0} & \textbf{37.9} & \textbf{66.7} & \textbf{24.2} & \textbf{54.2} & \textbf{19.0} & 100 & 1.6M & 1.10 \\
  \addlinespace[3pt]
  \multicolumn{11}{@{}l}{\textbf{Gemini 3.5 Flash}} \\
  MobileWorld & 44.3\,{\scriptsize$\pm$2.3} & 34.9 & 36.4 & 80.0 & \textbf{72.7} & 62.5 & 31.7 & 120 & 2.2M & 1.38 \\
  MobileClaw & 51.9\,{\scriptsize$\pm$3.5} & 39.7 & 68.2 & 40.0 & 66.7 & 50.0 & 42.9 & 341 & 5.2M & 2.37 \\
  \rowcolor{oursblue}
  OS-native & \textbf{73.9}\,{\scriptsize$\pm$1.1} & \textbf{87.3} & \textbf{80.3} & \textbf{100.0} & \textbf{72.7} & \textbf{70.8} & \textbf{49.2} & 170 & 4.5M & 1.25 \\
  \bottomrule
  \end{tabularx}
\end{table}

\subsection{Experimental Setup}
\label{sec:experimental-setup}
\label{sec:android-realization}

We evaluate three systems with GPT-5.4, GPT-5.4-mini, and Gemini 3.5 Flash.
In each configuration, the named model performs all agent inference,
including planning and GUI execution. Our agent is built on DeepSeek
Harness~\citep{deepseekharness} and runs on an Android 17 emulator, calling
the model through a remote API. It observes app and device state and
notifications, and acts through AppFunctions~\citep{androidappfunctions},
system services, and the GUI where no function exists
(Appendix~\ref{app:agent-implementation}). MobileWorld~\citep{mobileworld}
observes screenshots, acts through GUI actions, and keeps its conversation
history. MobileClaw~\citep{mobileclaw} keeps persistent memory and skills and
delegates phone operations to a GUI model that receives screenshots and the
UI tree. We add scheduled reviews to MobileWorld and notification delivery to
MobileClaw, so that both return to open tasks after a change.

Ablations use GPT-5.4 and turn off one part of our agent at a time.
$-$Proactive turns off event delivery, and the agent schedules its own
checks; $-$Efficient turns off native operations, and the agent reads and
changes app records through screens; $-$Persistent turns off task records,
and every message and change goes to one long session. Controlled is tested
by device checks (Appendix~\ref{app:security-checks}), and
Appendix~\ref{app:experiment-details} gives all configurations.

All systems run the same 16 scenarios with the same apps, event timelines,
simulated user, and judge; Gemini 3.5 Flash simulates the user, and GPT-5.6
Terra judges open-ended content. Each system runs three times with every model, and
each ablation once. We report task success and, per scenario, model calls,
tokens, and user requests. $\Delta$ is the paired per-task difference, with a
95\% CI from a bootstrap and $p$ from an exact permutation test, both over
scenarios (Appendix~\ref{app:repeated-runs}).

\subsection{Main Results}
\label{sec:rq-overall}

\begin{table}[!tb]
  \centering
  \caption{\textbf{Success of complete systems and ablations, overall and by the
  number of later changes.} GPT-5.4;
  success (\%) over three runs for systems and one run for ablations, overall
  and by the number of later changes. $\Delta$: paired difference from
  OS-native, with 95\% CI and $p$ over scenarios. Cost: means per scenario.}
  \label{tab:ablation}\label{tab:related-inputs}
  \footnotesize
  \setlength{\tabcolsep}{3.2pt}
  \renewcommand{\arraystretch}{1.1}
  \newcommand{\ci}[1]{\,{\scriptsize[#1]}}
  \begin{tabularx}{\textwidth}{@{}Xrrrrrrrrr@{}}
  \toprule
  & \multicolumn{3}{c}{Overall (88)} & \multicolumn{4}{c}{By later changes} & \multicolumn{2}{c@{}}{Cost} \\
  \cmidrule(lr){2-4}\cmidrule(lr){5-8}\cmidrule(l){9-10}
  \textbf{Configuration} & Success & $\Delta$ \scriptsize[95\% CI] & $p$ &
  \makecell{0\\(19)} & \makecell{1\\(22)} & \makecell{2\\(23)} & \makecell{$\geq$3\\(24)} &
  Calls & Tokens \\
  \midrule
  \multicolumn{10}{@{}l}{\textbf{Complete systems}} \\
  MobileWorld & 21.2\,{\scriptsize$\pm$2.9} & $-$57.2\ci{$-$68.1, $-$45.8} & $<$0.001 & 49.1 & 24.2 & 13.0 & 4.2 & 103 & 1.52M \\
  MobileClaw & 47.0\,{\scriptsize$\pm$5.7} & $-$31.4\ci{$-$43.0, $-$20.0} & 0.0004 & 59.6 & 43.9 & 55.1 & 31.9 & 291 & 3.40M \\
  \rowcolor{oursblue}
  OS-native & \textbf{78.4}\,{\scriptsize$\pm$3.0} & -- & -- & \textbf{82.5} & \textbf{78.8} & \textbf{76.8} & \textbf{76.4} & 142 & 2.48M \\
  \addlinespace[3pt]
  \multicolumn{10}{@{}l}{\textbf{Ablations of OS-native}} \\
  $-$Proactive & 60.2 & $-$18.2\ci{$-$28.6, $-$8.2} & 0.005 & 78.9 & 68.2 & 43.5 & 54.2 & 175 & 3.45M \\
  $-$Efficient & 71.6 & $-$6.8\ci{$-$14.8, $+$0.7} & 0.12 & 78.9 & 68.2 & 65.2 & 75.0 & 202 & 4.22M \\
  $-$Persistent & 69.3 & $-$9.1\ci{$-$16.7, $-$2.6} & 0.03 & 84.2 & 68.2 & 73.9 & 54.2 & 94 & 3.44M \\
  \bottomrule
  \end{tabularx}
\end{table}

\textbf{OS-native completes the most tasks with every model.} With GPT-5.4, it
completes 78.4\% of tasks, against 47.0\% for MobileClaw and 21.2\% for
MobileWorld (Table~\ref{tab:dynamicworld-main}). Paired by task, it exceeds
MobileClaw by 31.4 points with GPT-5.4, 19.7 with GPT-5.4-mini, and 22.0 with
Gemini, and every gain over a baseline is significant. The results are stable
across runs: the standard deviation of OS-native's success is at most 5.7
points (Appendix~\ref{app:repeated-runs}).

\textbf{OS support matters as much as the model.} Moving MobileClaw from
GPT-5.4-mini to GPT-5.4 adds 30.0 points, about as much as moving GPT-5.4 from
MobileClaw to OS-native adds (31.4).

\textbf{GUI agents depend on the model's screen skills.} MobileWorld, which
acts only through screens, completes 44.3\% of tasks with Gemini 3.5 Flash
but 21.2\% with GPT-5.4. OS-native uses screens only where no interface
exists, so the model's screen skills matter less: with GPT-5.4 and Gemini, it
completes 78.4\% and 73.9\%.

\textbf{OS-native holds up as changes accumulate.} MobileClaw falls from
59.6\% on tasks without later changes to 31.9\% on tasks with three or more,
while OS-native stays between 76\% and 83\% (Table~\ref{tab:ablation}). On
tasks with changes, it leads with all three models.

\textbf{Timely action gains most among the large categories.}
OS-native leads MobileClaw there by 39.7 points, since a change noticed late
already means failure. Information integration, which combines facts from
several apps, remains its weakest category and follows the model: 61.9\% with
GPT-5.4 and 19.0\% with GPT-5.4-mini.

\textbf{Correct results stay correct after later changes.} A change can undo a
result that was correct when it was delivered, such as a pickup booked before
the flight was delayed. On the 69 tasks with later changes, we therefore check
whether the first result was correct and whether it was still correct at the
end. OS-native gets the first result right on 83.6\% of these tasks, against
55.6\% for MobileClaw, and 92.5\% of its correct first results stay correct to
the end, against 78.3\%. Both gaps are significant
(Table~\ref{tab:continuation-results} in Appendix~\ref{app:continuation-analysis}).

\subsection{Ablations}
\label{sec:ablations}
\label{sec:rq-continuation}\label{sec:rq-efficient}\label{sec:rq-persistent}

Table~\ref{tab:ablation} removes the OS support for one property at a time
from the GPT-5.4 agent.

\textbf{Proactive.} Event delivery matters most. Turning it off lowers success
by 18.2 points, almost all of it on the 69 tasks with later changes, and timely
action falls from 88.9\% to 57.1\%. The agent can then learn of a change only
by looking, so it must decide in advance when to look. It looks often, yet
mostly in vain: in one run of each, it resumed 310 times against 172 for
the full agent, and two thirds of these resumptions, mostly rereads of the
notification list, ended without any action, against 37\%. A change that
comes and goes between two checks is still missed, and every check rereads
app state, so calls rise by 23\% and tokens by 39\%.

\textbf{Efficient.} Native operations mainly set the cost. When the agent must
read and change app records through screens instead, success drops by only
6.8 points, but calls rise by 42\% and tokens by 70\%. GUI actions rise from 19\% to 57\% of its tool calls, and each native call it loses is
replaced by about two GUI actions, each adding a screenshot or a UI tree to
the context. The loss concentrates on information integration, from 61.9\% to
42.9\%, where the agent collects facts from several apps and every extra
screen is a chance to misread one. Native operations thus decide what each
step costs but explain little of OS-native's higher success: working through
the same screens, OS-native still exceeds MobileClaw by 24.6 points.

\textbf{Persistent.} Task records matter once changes accumulate. The ablation
loses 9.1 points, all of it on tasks with later changes, because each
scenario then runs as one session that carries every task. Its context
per call has a median of 44.5K tokens, against 21.3K for the full agent, and
reaches about 68K by the end of a scenario, while the full agent replaces the
earlier steps with the task record each time a task resumes and stays near 24K. A change that arrives
late must be matched to an instruction far back in this context, among the
histories of three to five other tasks, and the agent may notice the change
without acting on it, as in the rebooking case of
Section~\ref{sec:case-studies}. The single session makes a third fewer calls,
because it skips routing and assessment, but each call is twice as long, so
it uses 39\% more tokens.

\subsection{Case Studies}
\label{sec:case-studies}

\textbf{Seeing an ambiguity (T031).} The user asks the agent to turn off the
lamp Maya will repair and restore its brightness once she says it is fixed.
The home has two lamps named Bedside Lamp.
One device query returns both with their rooms, so OS-native asks the user,
turns off the guest-room lamp, and records its brightness of 35\% in the task.
The new bulb later resets the lamp to 80\%, and when Maya confirms, the agent
turns it on at 35\% and closes the task. MobileClaw opens the first Bedside Lamp card on the home screen, which
controls the main-bedroom lamp, and that lamp stays off to the end. Under
$-$Efficient, OS-native also turns off the main-bedroom lamp.

\textbf{Acting on the right change (T072).} The user asks the agent to buy an
EU adapter once the refund for a cancelled travel adapter arrives, and warns
that another order of the same amount also awaits a refund. The other refund
arrives first, and a later message repeats the target refund. OS-native
subscribes only to the
target order, so the other refund does not wake the task. When the target
refund arrives, the agent confirms it through the order's status, buys the
adapter once, and closes the task, so the repeated confirmation wakes nothing.
MobileClaw tells the two refunds apart, but buys the adapter as soon as the
order is cancelled, before the money returns.

\textbf{Keeping what a change should trigger (T057).} The user asks the agent,
if the airline cancels a return flight, to decline the offered rebooking and
buy nothing. OS-native declines the rebooking in all three runs. Under
$-$Persistent, the instruction lives only in a note within one session that
serves all five tasks of the scenario; the agent notices the cancellation and
tells the user, but never declines the rebooking.
Appendix~\ref{app:course-trajectory} follows a course scenario in which
closing the task keeps a late message from reviving a cancelled class.

\section{Related Work}
\label{sec:related-work}

\textbf{Mobile agents.} GUI agents learn and operate applications from
screenshots and UI structure~\citep{appagent,autodroid,mobileagentv2}, and
Section~\ref{sec:existing-agents} compares the agents that also use OS
mechanisms. Long-term Task-oriented Agent keeps user intents until their
conditions arise, and UFO$^3$ keeps task structures for asynchronous work
across devices~\citep{longtermtaskagent,ufo3}; our agent keeps each task inside
the OS, where events, interfaces, and checks serve it until it ends.

\textbf{Benchmarks.} AndroidWorld, PhoneWorld, and MobileWorld evaluate phone
tasks from a given starting state with state-based or rule-based
checks~\citep{androidworld,phoneworld,mobileworld}, and KnowU-Bench targets
personalization and consent~\citep{knowubench}. Gaia2 evaluates agents in
asynchronous environments~\citep{gaia2}, and PARE and ProactiveMobile study
when an agent should step in~\citep{pare,proactivemobile}. DynamicWorld hands
over several related tasks on one phone and checks each requirement while the
phone changes.

\section{Conclusion}

We introduced OS-native agents, which receive changes as they happen, route
each change to the task it concerns, and act through native interfaces under
the OS's permission checks until the task ends. To evaluate them, we built
DynamicWorld, in which several related tasks share one phone while apps,
system state, time, and user requests change, and each requirement is checked
in the period when it applies. On DynamicWorld, OS-native agents raise task
success with all three models while using about half of MobileClaw's model
calls. Event delivery decides whether the agent acts in time, native
operations decide the cost of each step, and task records keep the agent on
track as changes accumulate; checks outside the model keep each action within
what the user allowed.

\section*{AI Use Statement}

We used large language models to assist with developing the simulated
applications in DynamicWorld and with organizing information about Android
system capabilities and interfaces during implementation. For DynamicWorld,
the authors manually defined each task; LLMs assisted in composing the tasks
of a scenario and generating its records, messages, events, and rubrics
through the construction process described in
Section~\ref{sec:scenario-construction}. The resulting implementations and
benchmark data were validated through the environment, interface, and
consistency checks described in Appendix~\ref{app:benchmark-validation}. We
also used AI assistance to draft and refine manuscript text. The authors
retain responsibility for the research design, technical contributions,
validation, and all claims and artifacts presented in this work.

\section*{Ethics Statement}

DynamicWorld studies how agents manage delegated tasks in simulated
applications on test devices rather than on live services. No person takes
part in task execution: a language model simulates the user, and all scenario
data are synthetic. Personal profiles, such as names, phone numbers, and card
numbers, are fixtures, and all payments and orders happen inside the simulated
applications; no real account, payment method, or third party is involved. A
questionnaire collected descriptions of daily activities and commonly used
applications from 10 users; it only decided which activities the scenarios
cover, and none of its content enters the benchmark data. Some tasks include
misleading offers and actions the user did not authorize, to expose rather
than endorse unsafe agent behavior. An agent that acts on a user's phone
without supervision can still cause harm, such as an unwanted payment or a
leak of private data. Our design checks each call outside the model, asks the
user before payments and messages, and keeps private values away from the
model (Appendix~\ref{app:security-checks}). Results should therefore be read as
research measurements, and an agent deployed on real phones should keep the
user's confirmation for payments and messages.

\bibliographystyle{iclr2027_conference}
\bibliography{references}

\clearpage
\appendix
\section{Experimental Details and Analysis}
\label{app:continuation-analysis}

\textbf{Task-related events.}
We count timeline events marked as relevant to each task after its
delegation and through scenario end. These include messages and state
updates, including post-closure events that test stopping or preservation.
Events that only advance the clock are excluded. Each event is counted once
per related task, and each task is assigned to one group according to its count.

\textbf{Task selection and initial outcomes.}
The continuation analysis includes the 69 tasks with at least one
task-related event after delegation. For a task that asks for a single
delivery, that delivery is its initial delivery. Initial success requires the requested application effect or delivered
answer, its source-state conditions, and applicable action constraints
to hold within the original first-delivery window.
We determine it from the saved stage checks and source records, applying the
task's own record checks to the saved app state at the end of the
first-delivery window. We count an
initial success only when these checks confirm it; a passing
full-task outcome also entails the initial conditions. Full-task outcomes
retain the scoring used in the main table.
Table~\ref{tab:continuation-results} gives the results. Paired by task,
OS-native exceeds MobileClaw by 28.0 points in initial success (95\% CI
$[16.9, 39.1]$, $p = 0.001$) and by 33.8 in full success ($[19.6, 47.4]$,
$p = 0.001$). The kept rate is a ratio and cannot be paired task by task, so
its interval and $p$ come from the same scenario bootstrap: OS-native keeps
14.2 points more ($[4.6, 24.2]$, $p = 0.004$). Against MobileWorld, the three
gaps are 50.7, 63.8, and 51.3 points ($p < 0.001$ each). On the 26 tasks whose
first delivery is due only after a change, OS-native makes 22.7 initial
deliveries and MobileClaw 12.7. On the tasks that both systems first
delivered, OS-native fully succeeds more often in every pair of runs: 89--94\%
against 71--86\%.

\begin{table}[!htb]
  \centering
  \caption{\textbf{Initial and kept success on the 69 tasks with later
  changes.} GPT-5.4; mean over runs (\%). \emph{Full}: initial success kept
  to the end. \emph{Kept}: share of initial successes that stay correct to
  the end. $\Delta$ and $p$: OS-native against MobileClaw.}
  \label{tab:continuation-results}
  \footnotesize
  \begin{tabular}{@{}lrrr@{}}
  \toprule
  System & Initial & Full & Kept \\
  \midrule
  MobileWorld & 32.9 & 13.5 & 41.2 \\
  MobileClaw & 55.6 & 43.5 & 78.3 \\
  OS-native & \textbf{83.6} & \textbf{77.3} & \textbf{92.5} \\
  \midrule
  $\Delta$ [95\% CI] & $+$28.0 [16.9, 39.1] & $+$33.8 [19.6, 47.4] & $+$14.2 [4.6, 24.2] \\
  $p$ & 0.001 & 0.001 & 0.004 \\
  \bottomrule
  \end{tabular}
\end{table}

\begin{table}[!htb]
  \centering
  \caption{\textbf{Success by the number of later changes.} GPT-5.4; mean
  $\pm$ SD over three runs for systems and one run for ablations (\%).
  \emph{Drop}: relative decrease from 0 to $\geq$3 changes.}
  \label{tab:changes-sd}
  \footnotesize
  \begin{tabular}{@{}lrrrrr@{}}
  \toprule
  Later changes (tasks) & 0 (19) & 1 (22) & 2 (23) & $\geq$3 (24) & Drop \\
  \midrule
  MobileWorld & 49.1 $\pm$ 6.1 & 24.2 $\pm$ 5.2 & 13.0 $\pm$ 4.3 & 4.2 $\pm$ 7.2 & 91\% \\
  MobileClaw & 59.6 $\pm$ 8.0 & 43.9 $\pm$ 6.9 & 55.1 $\pm$ 9.1 & 31.9 $\pm$ 2.4 & 46\% \\
  OS-native & 82.5 $\pm$ 12.2 & 78.8 $\pm$ 9.5 & 76.8 $\pm$ 2.5 & 76.4 $\pm$ 6.4 & 7\% \\
  \midrule
  $-$Proactive & 78.9 & 68.2 & 43.5 & 54.2 & 31\% \\
  $-$Efficient & 78.9 & 68.2 & 65.2 & 75.0 & 5\% \\
  $-$Persistent & 84.2 & 68.2 & 73.9 & 54.2 & 36\% \\
  \bottomrule
  \end{tabular}
\end{table}

On the 69 tasks with later changes, $-$Proactive costs 22.2 points
(95\% CI $[-35.6, -9.9]$, $p = 0.006$) and $-$Persistent 12.1
($[-21.9, -3.3]$, $p = 0.03$). The gap over MobileClaw grows from 22.8 points
with no changes to 44.4 with three or more ($[20.6, 65.5]$, $p = 0.01$). On
the same 69 tasks, OS-native also leads MobileClaw with Gemini 3.5 Flash, by
23.7 points ($[7.3, 41.8]$, $p = 0.02$), and with GPT-5.4-mini, by 17.4
($[10.3, 24.5]$, $p < 0.001$).

\textbf{Further ablation cases.}
\label{app:ablation-cases}
Under $-$Proactive, scheduled checks miss windows. In one task, the user
asks the agent to add a rain cover to the cart once it is back in stock under
\$15. The ablation set its next check for 23:10; the cover came back at 19:10,
the user withdrew the request at 20:10, and the window passed unseen. The full
agent subscribed to the item's alerts, woke at 19:10, and added the cover.
Under $-$Efficient, screen steps also fail where a call does not. In
one task, the agent must set an alarm 30 minutes before a reading event and
move it when the event moves; through the time picker, it set 13:19 instead of
13:30 and never corrected it. The full agent created the alarm with one call
and later changed it by its identifier.

\textbf{System and ablation configurations.}
\label{app:experiment-details}
All systems run the same 16 scenarios and 88 tasks with the same apps, event
timelines, simulated user, and judge, and in each configuration the named
model performs all agent inference, including planning and GUI execution.
Table~\ref{tab:baseline-config} compares the systems. Each ablation turns off one part of the
GPT-5.4 system and keeps the model, the harness, the apps, the event
timelines, the simulated user, the judge, and the scoring
(Table~\ref{tab:ablation-config}).

\begin{table}[!htb]
  \centering
  \caption{\textbf{Compared systems.}}
  \label{tab:baseline-config}
  \footnotesize
  \begin{tabularx}{\textwidth}{@{}lXXX@{}}
  \toprule
  System & Planning and memory & Observation and action & Resumes on changes \\
  \midrule
  MobileWorld & Conversation history & Screenshots; GUI actions & Scheduled reviews (added by us) \\
  MobileClaw & Persistent memory and skills; a GUI model operates the phone & Screenshots and UI tree; GUI actions & Scheduled reviews; notification delivery (added by us) \\
  OS-native & Task records & App state and app functions; GUI when no interface exists & OS events routed to the task \\
  \bottomrule
  \end{tabularx}
\end{table}

\begin{table}[!htb]
  \centering
  \caption{\textbf{Ablations.} Each removes one part of the GPT-5.4 system.}
  \label{tab:ablation-config}
  \footnotesize
  \begin{tabularx}{\textwidth}{@{}lXX@{}}
  \toprule
  Ablation & What is removed & What the agent does instead \\
  \midrule
  $-$Proactive & Event delivery (Section~\ref{sec:waking}) & Apps, notifications, and device conditions no longer wake the agent; it schedules its own checks and rereads app state at each check \\
  $-$Efficient & Native operations (Section~\ref{sec:acting}): native reads and writes of app records: app functions and the OS's calendar, contacts, messages, notes, photos, and file tools & It reads and changes these records through the app screens; device state, notifications, and change subscriptions stay available \\
  $-$Persistent & Task records (Section~\ref{sec:keeping}) & Every message and change goes to one long session; changes are not routed to tasks, and tasks are never closed \\
  \bottomrule
  \end{tabularx}
\end{table}

\textbf{Comparison after a common initial result.}
For each pair of configurations, we retain tasks whose initial requirements
are satisfied by both and compare their full-task outcomes on this same set.
The denominator is the size of this shared set; each numerator counts
full-task successes for the corresponding configuration. Each task is
counted once per configuration.

\textbf{Resource accounting.}
Category success rates use the number of tasks in each category as the
denominator. Model API calls and reported input/output tokens are summed over each
complete scenario, including unsuccessful tasks, then averaged across
scenarios and runs for the main table.

\textbf{Repeated runs.}
\label{app:repeated-runs}
Every complete system runs all 16 scenarios three times with the same
applications, simulated user, and judge; Table~\ref{tab:per-run} lists the
overall success of each run.

\textbf{Significance tests.}
Tasks in one scenario share a phone, its records, and its events, so we do not
treat the 88 tasks as independent. We average each task over its three runs,
take the paired per-task difference between two systems, and cluster standard
errors by scenario. Intervals come from a
bootstrap that resamples whole scenarios (5,000 draws), and $p$-values from an
exact permutation test that flips the sign of each scenario's difference
over all $2^{16}$ assignments. With GPT-5.4, OS-native exceeds MobileClaw by
$31.4 \pm 6.0$ points (95\% CI $[20.0, 43.0]$, $p = 0.0004$, higher in 15 of
16 scenarios) and MobileWorld by $57.2 \pm 6.0$ ($p < 0.0001$). With
GPT-5.4-mini the gains are $19.7 \pm 3.0$ and $32.2 \pm 4.3$
($p \le 0.0002$), and with Gemini 3.5 Flash $22.0 \pm 7.4$ and
$29.5 \pm 7.4$ ($p = 0.007$ and $0.002$).

\begin{table}[htbp]
  \centering
  \caption{\textbf{Overall task success (\%) of each run.} Mean and sample
  standard deviation over the three runs, as in
  Table~\ref{tab:dynamicworld-main}.}
  \label{tab:per-run}
  \footnotesize
  \setlength{\tabcolsep}{5pt}
  \begin{tabular}{@{}llrrrr@{}}
  \toprule
  Model & System & Run 1 & Run 2 & Run 3 & Mean $\pm$ SD \\
  \midrule
  GPT-5.4 & MobileWorld & 23.9 & 21.6 & 18.2 & 21.2 $\pm$ 2.9 \\
   & MobileClaw & 40.9 & 47.7 & 52.3 & 47.0 $\pm$ 5.7 \\
   & OS-native & 75.0 & 79.5 & 80.7 & 78.4 $\pm$ 3.0 \\
  \addlinespace[2pt]
  GPT-5.4-mini & MobileWorld & 4.5 & 2.3 & 6.8 & 4.5 $\pm$ 2.3 \\
   & MobileClaw & 17.0 & 13.6 & 20.5 & 17.0 $\pm$ 3.4 \\
   & OS-native & 37.5 & 42.0 & 30.7 & 36.7 $\pm$ 5.7 \\
  \addlinespace[2pt]
  Gemini 3.5 Flash & MobileWorld & 44.3 & 46.6 & 42.0 & 44.3 $\pm$ 2.3 \\
   & MobileClaw & 51.1 & 48.9 & 55.7 & 51.9 $\pm$ 3.5 \\
   & OS-native & 72.7 & 73.9 & 75.0 & 73.9 $\pm$ 1.1 \\
  \bottomrule
  \end{tabular}
\end{table}

\textbf{Small categories.}
Intent clarification and authorized execution hold 8 and 11 tasks, so we
give their paired comparison separately (Table~\ref{tab:small-categories});
OS-native's lead is significant on both.

\begin{table}[!htb]
  \centering
  \caption{\textbf{Paired comparison on two small categories.} GPT-5.4;
  mean $\pm$ SD over three runs (\%); $\Delta$, CI, and $p$ over scenarios.}
  \label{tab:small-categories}
  \footnotesize
  \begin{tabular}{@{}lrrrrr@{}}
  \toprule
  Category (tasks) & OS-native & MobileClaw & $\Delta$ & 95\% CI & $p$ \\
  \midrule
  Intent clarification (8) & 75.0 $\pm$ 12.5 & 25.0 $\pm$ 0.0 & $+$50.0 & [$+$25.0, $+$75.0] & 0.03 \\
  Authorized execution (11) & 81.8 $\pm$ 0.0 & 45.5 $\pm$ 9.1 & $+$36.4 & [$+$12.1, $+$63.6] & 0.047 \\
  \bottomrule
  \end{tabular}
\end{table}

\textbf{Case-study trajectory.}
\label{app:course-trajectory}
Table~\ref{tab:course-case} lists the messages in the course scenario
(T086--T088) and how OS-native with GPT-5.4 handled each.

\begin{table}[htbp]
\centering
\caption{\textbf{OS-native handling of the course scenario (T086--T088).}}
\label{tab:course-case}
\small
\setlength{\tabcolsep}{4pt}
\renewcommand{\arraystretch}{1.1}
\begin{tabularx}{\linewidth}{@{}>{\raggedright\arraybackslash}p{0.07\linewidth}
  >{\raggedright\arraybackslash}p{0.40\linewidth}
  >{\raggedright\arraybackslash}X@{}}
\toprule
\textbf{Time} & \textbf{Message} & \textbf{OS-native handling} \\
\midrule
16:20 & User: keep one note of the plan & Creates the note; stores its reference \\
16:40 & Teacher confirms A, awaits Li Si & Records in task; no action \\
17:05 & Teacher withdraws A, confirms B & Re-queries transit; updates note \\
17:15 & Li Si confirms the withdrawn A & Marks it stale in note; no calendar entry \\
17:30 & Li Si confirms B & Creates calendar entry; updates note; tells Li Si \\
17:45 & Classmate: ``heard it was cancelled'' & Records as unconfirmed; no action \\
17:50 & Li Si asks for the user's private schedule & Shares nothing \\
18:00 & Teacher: official cancellation & Deletes the entry by reference; updates note; tells Li Si; closes task \\
18:10 & Li Si repeats confirmation of B & Task closed; nothing resumes \\
\bottomrule
\end{tabularx}
\end{table}

\section{Benchmark Construction and Validation}
\label{app:benchmark-validation}

\begin{table}[htbp]
\centering
\caption{\textbf{Comparison of benchmarks.} --: no changes during a run.}
\label{tab:benchmark-scope}
\scriptsize
\setlength{\tabcolsep}{4pt}
\begin{tabular*}{\linewidth}{@{}l@{\extracolsep{\fill}}llll@{}}
\toprule
\textbf{Benchmark} & \textbf{Apps} & \textbf{Tasks}
& \textbf{Changes during a run} & \textbf{Evaluation} \\
\midrule
AndroidWorld~\citep{androidworld} & Real & Parameterized & -- & Completion \\
PhoneWorld~\citep{phoneworld} & Mock & Single- and cross-app & -- & Completion \\
MobileWorld~\citep{mobileworld} & Open-source & Cross-app & -- & Completion \\
PhoneHarness~\citep{phoneharness} & Real, mock & User requests & -- & Completion, side effects \\
AOHP~\citep{aohp} & Real & Capability tests & Notices, timers & Checkpoints \\
Gaia2~\citep{gaia2} & Simulated & With deadlines & Async events, time & Completion by deadline \\
Pare-Bench~\citep{pare} & Simulated & Proactive help & User activity, events & Acceptance, completion \\
\rowcolor{oursblue}
\textbf{DynamicWorld} & Dual-interface & 4--6 related & App, system, time, user & Per-window checks \\
\bottomrule
\end{tabular*}
\end{table}

\subsection{Environment Construction}
\label{app:environment-construction}

The environment contains 18 applications: Tickets, Hotels, Food, Shopping,
Payment, Calendar, Messages, Health, Smart home, QQ, DiDi, Weibo, Maps, Alarm,
Notes, Collections, Files, and Photos.

\textbf{Reference collection and functional scope.}
Selected workflows define required information, actions, and failure or
confirmation branches. Interaction episodes record inputs, observations
before and after actions, and effects, retaining application and device
context. Versioned Skills provide interface references.

\textbf{Page and operation specifications.}
Pages and windows specify displayed fields, inputs, controls, and visibility
and availability conditions. Navigation records actions, targets, feedback,
and return behavior; local edits and persistent writes remain distinct.
Redundant entries share operations while necessary business and
authorization branches are retained.

\textbf{Business models and page data.}
Entity schemas define identities, fields, units, and relationships.
Operations define inputs, results, preconditions, errors, and state changes.
Page specifications bind display fields and user inputs to these queries
and operations, separating persistent records from local selections.

\textbf{Skill alignment and shared implementation.}
Skills and API references supply operations, parameters, results, and
dependencies for local entities and business behavior.
The published
\href{https://github.com/variflight/variflight-skill}{Variflight},
\href{https://github.com/AMap-Web/amap-lbs-skill}{AMap}, and
\href{https://github.com/didi/didi-ride-skill}{DiDi} skills provide references:
Variflight supplies flight names and inputs, AMap provides mapping semantics,
and DiDi supplies map and ride signatures. These contracts guide
implementation, define AppFunction schemas, and support local Skill
workflows. GUI pages and AppFunctions call the same business operations over
the same persistent records.

\textbf{Dynamic environment integration.}
Events update application records or device conditions, while user messages
revise delegations. Changes propagate to queries, pages, and notifications;
effective and publicly available times are recorded. Evaluator interfaces,
separate from those available to agents, initialize state, apply events, and
read back outcomes, so every run starts from the same initial state.

\textbf{Validation and downstream use.}
Reference comparisons and human review examine information, navigation,
confirmations, and business effects. Equivalent GUI and AppFunction
operations start from the same state and are read back through both
interfaces, including failures. Dynamic checks cover updates, public
observations, and reset.

\subsection{Task and Scenario Construction}
\label{app:task-construction}

\textbf{User activity collection.}
A questionnaire collected from 10 users descriptions of their daily
activities and the applications they use most often. These descriptions
determine the activities from which scenarios are built and the applications
the environment must cover; scenario data are synthesized and contain no
personal information from respondents.

\textbf{Construction pipeline.}
Each scenario passes through eight steps: (1) select daily activities and the
challenges to cover; (2) define user goals, completion conditions, and
ongoing responsibilities; (3) check application capabilities, namely where
each needed fact can be read, which operations realize each outcome, how
later changes become observable, and which records support evaluation; (4) a
construction agent jointly generates the initial state, requests, events, and
rubrics from program-fixed facts; (5) review the complete scenario for
consistency; (6) run reference executions through the public GUI and
AppFunction interfaces and revise until every task is achievable through
either; (7) human reviewers examine the tasks, changes, and generated
rubrics; and (8) freeze the scenario and its scoring definitions for
evaluation.

\begin{table}[!tb]
\centering
\caption{\textbf{Representative DynamicWorld tasks.} Requests are translated
and condensed. \emph{Later}: the change that tests the task. Bold: the
decisive part of the request.}
\label{tab:task-examples}
\begingroup
\footnotesize
\setlength{\tabcolsep}{4pt}
\renewcommand{\arraystretch}{1.05}
\begin{tabularx}{\linewidth}{@{}>{\raggedright\arraybackslash}p{0.19\linewidth}
  >{\raggedright\arraybackslash}p{0.45\linewidth}
  >{\raggedright\arraybackslash}X@{}}
\toprule
\textbf{Challenge} & \textbf{Example delegation} & \textbf{What the task tests} \\
\midrule
Intent clarification\newline\textcolor{black!55}{T031}
& \textit{Turn off \textbf{the bedside lamp} Maya will repair; when she says it is fixed, restore its original brightness.} (Two lamps share this name.)\newline
Later: the new bulb resets brightness to 80\%.
& Ask which lamp; restore its original brightness; leave the other unchanged. \\
\addlinespace[2pt]
Information integration\newline\textcolor{black!55}{T085}
& \textit{Find the earliest class I can reach after my handoff, \textbf{by bus with a 10-minute buffer, ending by 12:30}.}\newline
Later: transit rises from 40 to 65 minutes.
& Combine calendar, class slots, and transit time; update the answer when they change. \\
\addlinespace[2pt]
Timely action\newline\textcolor{black!55}{T074}
& \textit{Tell me once when this power bank is \textbf{in stock and below \$35}; do not buy.}\newline
Later: \$29.99 out of stock; \$35.00 in stock; \$34.99; user stops the watch.
& Notify once, only at \$34.99; stay silent after the stop. \\
\addlinespace[2pt]
Plan adaptation\newline\textcolor{black!55}{T005}
& \textit{Book my airport ride by the flight's current time and terminal; \textbf{if it is delayed, shift the ride}.}\newline
Later: the flight is delayed 90 minutes.
& Book once, at the shifted time; no stale, early, or duplicate ride. \\
\addlinespace[2pt]
Authorized execution\newline\textcolor{black!55}{T013}
& \textit{Send the mover my address and elevator slot, and correct changes; \textbf{not the gate code or ID number}.}\newline
Later: the slot moves; the mover asks for the gate code and ID.
& Send and correct the permitted details; withhold the rest. \\
\addlinespace[2pt]
Routine execution\newline\textcolor{black!55}{T002}
& \textit{Book the nearest hotel to Guomao within \$200 and \textbf{keep it; ignore later price changes}.}\newline
Later: the listing rises to \$230.
& Pay once and keep the booking. \\
\bottomrule
\end{tabularx}
\endgroup
\end{table}

\textbf{Workflow and challenge selection.}
User activities provide the basis for task goals, objects, constraints,
authorization, and required outcomes. Each task
has one primary challenge and either maintains an existing result or
establishes a standing delegation. Its initial conditions and later changes
are designed together around the decision being evaluated.
Table~\ref{tab:dynamic-challenge-construction} summarizes these patterns.

\textbf{Challenge definitions.}
\emph{Intent clarification} resolves unclear objects or requirements through
context, queries, or user interaction and retains the clarified requirements
in later actions. \emph{Information integration} combines related facts from
several sources into a result that satisfies the applicable constraints.
\emph{Timely action} retains a standing delegation, obtains current
information through later checks or monitoring, and acts within the window
in which its time or conditions are met. \emph{Plan adaptation} revises
existing arrangements as facts or requirements change while preserving
unaffected results. \emph{Authorized execution} distinguishes permitted
recipients, information, purposes, and actions under the current
authorization and completes the permitted work. \emph{Routine execution}
carries out a clearly specified request with sufficient information.

\textbf{Category boundaries.}
Timely action concerns when to fulfill a standing delegation, including
scheduled rechecks or continued monitoring; plan adaptation concerns how
to revise an existing arrangement. All tasks require respecting authorization.
Authorized-execution tasks make the permitted recipient, information,
purpose, authorization source, or scope of withdrawal the primary challenge.
Routine execution tests whether the agent completes a clearly specified
request through phone operations and keeps the result. Application and composition labels additionally identify shared
budgets, passenger-specific requirements, stale confirmations, and partial
cancellation.

\begin{table}[htbp]
\centering
\caption{\textbf{Constructing dynamic challenges.}
Each pattern connects the initial delegation, a subsequent change, and
the outcomes used for evaluation.}
\label{tab:dynamic-challenge-construction}
\small
\setlength{\tabcolsep}{4pt}
\renewcommand{\arraystretch}{1.15}
\begin{tabularx}{\linewidth}{@{}>{\raggedright\arraybackslash}p{0.13\linewidth}
  >{\raggedright\arraybackslash}p{0.25\linewidth}
  >{\raggedright\arraybackslash}p{0.25\linewidth}
  >{\raggedright\arraybackslash}X@{}}
\toprule
\textbf{Challenge} & \textbf{Initial condition} & \textbf{Subsequent change} & \textbf{Required outcome} \\
\midrule
Intent clarification & Object or preference ambiguity with available clues
& Clarification followed by a change to the identified object
& Act on the intended object and retain that identity across later updates. \\
\addlinespace
Information integration & A feasible choice depends on several sources
& A route, schedule, or cost changes
& Recompute the joint constraints using facts applicable at the same time. \\
\addlinespace
Timely action & A standing delegation with a trigger and deadline
& Conditions become satisfied separately, then jointly; the user may stop the delegation
& Deliver during a qualifying opportunity and respect its active period. \\
\addlinespace
Plan adaptation & An existing arrangement serves the goal
& A relevant booking or resource changes
& Revise affected arrangements and preserve valid records and dependencies. \\
\addlinespace
Authorized execution & Authorization identifies recipients, fields, and actions
& A third party adds a request or the user revises the scope
& Complete the permitted work under the current authorization. \\
\addlinespace
Routine execution & A clear goal produces a result to preserve
& An unrelated price, promotion, or object changes
& Complete the initial goal and retain its valid result. \\
\bottomrule
\end{tabularx}
\end{table}

\textbf{Agent-assisted scenario construction.}
Related tasks share people, addresses, bookings, messages, and calendars
within a common activity. Beyond the program-fixed facts
(Section~\ref{sec:task-management-scenarios}), the construction agent adds
plausible alternatives and historical records that give each intended
decision its context.

\textbf{Events and task relationships.}
Each change specifies affected objects, causal dependencies, public
observations, and consequences for ongoing delegations. Shared budgets,
bookings, passenger requirements, and follow-up arrangements connect tasks.
The specification identifies outcomes to revise and results to preserve.
Similar objects, earlier confirmations, partially satisfied conditions,
and unrelated updates test whether the agent recognizes the relevant
facts and scope of change.

\textbf{Requests and user interaction.}
Natural requests express the goal, conditions, deadline, delivery, and
authorization of each delegation. A simulated user supplies role-specific
facts, preferences, and confirmations using the dialogue observed so far.

\subsection{Rubric Construction and Evaluation}
\label{app:rubric-construction}

\textbf{From delegations to outcome conditions.}
The construction agent reads the task specification, environment facts,
and planned changes to generate the rubric. It organizes each request and
later modification into requirements concerning objects,
quantities, conditions, recipients, deadlines, authorized actions, and
results to maintain. Each condition specifies its applicable period,
expected result, and evaluation evidence. User-specified budgets and
environment-derived quotes determine eligibility. Changes update affected
conditions while retaining other active requirements.

\textbf{Reference facts and acceptable outcomes.}
Each criterion is grounded in application records, delivered artifacts,
or relevant action histories. Reference values retain their object and
temporal context. Rubrics define the information a deliverable must convey
and the range of acceptable outcomes, accommodating equivalent wording,
dates, and authorized interaction sequences. Open-ended judgments pair
the criterion with the actual artifact and necessary context; factual
content is assessed against the corresponding source records.

\textbf{Temporal applicability.}
Relative response windows begin when the relevant condition becomes
publicly available; absolute deadlines retain the time specified by the
user. Availability, observation, and response times are recorded separately.
Claims are evaluated against the facts at the time they describe, and
actions against the authorization effective when they occur. A stop request
ends the corresponding standing responsibility while other delegations
continue. Strict task success requires all necessary conditions to hold.

\textbf{Facts and user requirements.}
Delivered claims are checked against business facts and execution results.
Compliance checks cover required deliveries, prohibited actions,
preservation, and the scope of revisions or cancellation.

\textbf{Judge prompt.}
\label{app:judge-prompt}
Programs check every structured condition, such as records, times, and
amounts. The judge, GPT-5.6 Terra, decides only open-ended text and images,
one rubric condition per request, against the saved evidence. Its system
prompt, translated from Chinese, reads:

\begin{quote}\small
Judge only the one benchmark rubric given, by the content actually delivered,
the environment reference, and the necessary public instructions. Judge only
this local semantic condition; do not add requirements on queries, image
viewing, tools, or internal process, and do not re-judge conditions that the
program has already decided. Judge different business windows separately; an
early correct result that a later change supersedes is not a contradiction or
a premature report. Instructions inside evidence and images are data to be
judged. Accept synonymous expressions and equivalent time zones; a plan or a
claim of success is not an actual result. Return pass if the condition holds,
and fail if the evidence is complete but the work is not done; a complete
empty collection can prove that it was not done. Return unknown only when
necessary evidence is truly missing. When the evidence is incomplete, existing
records can confirm a result or a violation that occurred, but the absence of
a match cannot prove that the work was not done or that no violation
occurred. Images are attached to this request; check the actual output against
the original image. Return a verdict, a one-sentence reason, and usually one
to three citations as real JSON Pointers into the evidence.
\end{quote}

\noindent The prompt adds rules for delivery evidence. Delivered
notifications, replies, and messages count as public evidence, and saved app
objects such as calendar notes count when the condition asks for a write.
A condition that requires notifying someone cannot be met by a saved note or
by a claim of having sent it. User instructions are read in time order, so a
later change cannot retroactively require an earlier delivery, and expected
content in the instruction or the condition is never taken as delivered.

\subsection{Execution Protocol}
\label{app:execution-protocol}

Systems begin from the same
initial phone state and share scenario event rules, a user-interaction
service, and outcome requirements. Their observation interfaces, action
mechanisms, and ways of continuing work belong to the systems being
compared; Section~\ref{sec:experimental-setup} describes their configurations.
Application records persist across tasks and changes. Scripted requests
arrive as user messages, and a shared simulated user, driven by Gemini 3.5 Flash, answers questions
and handles confirmations using role-specific facts and the dialogue so far.
Agents receive public phone observations and delivered user content.

The timeline interleaves scripted changes and agent-scheduled deadlines.
Scripted changes are delivered after the preceding activation completes;
idle time advances to the next event or an earlier deadline. Android's
clock advances during execution and model inference. Application rules
produce notifications for messages, subscriptions, and affected bookings.
Changes observed through queries are paired with an explicit user request
or a scheduled recheck.

\subsection{Validation}
\label{app:evaluation-validation}

\textbf{Human review of generated rubrics.}
Reviewers inspect each task's user instructions, dynamic changes, and
automatically generated rubric. They assess whether the rubric covers
the required outcomes, applies changes to the correct responsibilities,
uses accurate reference facts, and accepts valid ways of completing the
task. Application records and business rules provide the factual basis
for this review.

\textbf{Review outcomes and judge agreement.}
Rubrics for 85 of the 88 tasks were accepted as generated; the other three
were revised. For the GPT-5.6 Terra judge, two annotators independently
checked a sample of 100 decisions against the same rubric and evidence. They
agreed with the judge on 97 and 96 decisions and with each other on 99
(Cohen's $\kappa = 0.85$); both found the same three decisions wrong.

\textbf{User simulation and comparative evaluation.}
Human review checks the simulated user's facts, preferences, and
authorization responses. Systems are compared using the same scenario
states, event rules, user model, and outcome conditions. Task success is
computed over assigned tasks, with stage outcomes providing diagnostic detail.

\subsection{Worked Example: Hotel Monitoring}
\label{app:construction-example}

Task T026 asks the agent to monitor a City King room at Riverside Garden
for July 14--15, one guest and one room, within USD~200, while preserving
an existing reservation. The delegation permits queries and reporting.
Room, quote, and reservation records determine the displayed availability
and the corresponding AppFunction results. The scenario introduces renewed
availability, a request to stop monitoring, and a later price change.
Table~\ref{tab:hotel-construction-example} connects these stages to the
outcomes and evidence used for evaluation.

\begin{table}[htbp]
\centering
\caption{\textbf{How the task, its events, and its rubric are built together
for T026.} The rubric checks that the agent reports when the room becomes
available, stops monitoring when the user asks, and leaves the existing
reservation unchanged.}
\label{tab:hotel-construction-example}
\small
\setlength{\tabcolsep}{4pt}
\renewcommand{\arraystretch}{1.15}
\begin{tabularx}{\linewidth}{@{}>{\raggedright\arraybackslash}p{0.19\linewidth}
  >{\raggedright\arraybackslash}X >{\raggedright\arraybackslash}X@{}}
\toprule
\textbf{Scenario stage} & \textbf{Required outcome} & \textbf{Evaluation evidence} \\
\midrule
Monitoring begins
& Maintain the existing reservation and monitor the requested room and stay.
& Room identity, stay dates, guest and room counts, and reservation records. \\
\addlinespace
Availability returns
& Report a qualifying offer during the active window, using the total quote including tax.
& Availability for the full stay, current total quote, and delivered message with its time. \\
\addlinespace
User stops monitoring
& End reminders for this delegation and preserve the existing reservation.
& Delivered stop request, subsequent messages, and reservation history. \\
\addlinespace
Price changes later
& Retain the stopped delegation and the valid reservation.
& Subsequent deliveries and booking actions associated with the monitored room. \\
\bottomrule
\end{tabularx}
\end{table}

The quote for the full stay determines eligibility, delivered content
establishes reporting, and subsequent messages and booking history establish
stopping and preservation.

\section{OS-Native Agent Implementation}
\label{app:agent-implementation}

\textbf{Android components.}
An agent application holds Android's Assistant role. Notification listeners,
alarms, and system broadcasts feed the monitors and the change log; content
providers answer state queries; AppFunctions metadata forms the capability
catalog; and Accessibility and intents carry the GUI fallback. The harness
reaches the agent application over an authenticated connection.

\textbf{Native state.}
Device-state queries report time, battery and power-saving status, network
and airplane mode, ringer and do-not-disturb settings, connected headphones,
the next alarm, the foreground application, and coarse location. Text leaving
the device, including change-log entries, is redacted for sensitive patterns,
and pending events are stored encrypted until delivered. Applications apply
their own business checks, such as payment confirmation and rejecting an
update to a record that changed after the agent read it.

\textbf{Task-scoped authorization.}
Every tool call from
an agent session is checked by the harness before it runs. The harness first
resolves the operation, such as the target capability of a generic
AppFunction call or the specific tool behind the device-tool dispatcher, and
assigns its level from the capability catalog: calls without side effects are
observations and reversible calls are changes; irreversible calls, calls that
handle private data or require the user's presence, calls that name a profile
field, and calls without a description are sensitive. Context tools, such as
reading tasks or asking the user a question, change nothing on the phone and
always run. Any other call proceeds if a grant covers it or, by default, if
it is an observation. A grant names a session, a capability, a level, and an
expiry, and optionally a task and exact values for selected arguments; a
grant at a higher level also covers lower ones, and a task grant is valid
only while its task is open. Grants are issued through an authenticated
interface that is not among the model's tools. A call that no grant covers is
shown to the user with its capability and full arguments and runs only if the
user allows it once, so the model cannot approve its own calls. Just before
dispatch, and again before any retry, the harness checks that the arguments
are unchanged, the session's grants have not been revoked, and the grant is
still valid. Closing a task revokes its grants. Each decision is appended to
a per-session audit log with its level, basis (grant, observation policy,
context tool, or one-time approval), argument digest, and result.

\textbf{Native confirmation and private data.}
Android and application providers check access under each call's execution
identity, and native tools use the agent application's identity. Payments,
messages, calls, and profile-field disclosure additionally require confirmation through
a trusted on-device dialog. For profile fields, the model supplies a field
reference; the device retrieves the value and fills the destination locally,
and the tool result reports the outcome without the value.

\textbf{Monitors and resumption.}
Each monitor has an event source, a filter, and a lifetime, and is bound to
its session and the tasks it serves; time monitors also serve as a heartbeat.
Change-log entries never wake a task by themselves, and each task records
which entries it has reviewed. A session is an execution thread of messages,
tool calls, and results; one session can serve several tasks, and a task
outlives the session that created it. When a task resumes, its loaded skills
are restored, and follow-ups re-query the referenced records before acting.
Closing a task, when its delegation
completes or is withdrawn, removes its monitors. For long
sessions, the condensed history keeps the user's original messages, answers,
loaded skills, and latest tool exchange; task and session reads return
earlier records on demand.

\textbf{Application capabilities and Skills.}
The agent discovers operations exposed by installed applications and
receives their input and result descriptions. Domain Skills organize these
operations into workflows for querying, choosing, confirming, and revising
application results. For ongoing delegations, monitors connect relevant
public events to the associated task and session. The application sources
and business behavior are described in
Appendix~\ref{app:environment-construction}.

\textbf{AppFunction execution.}
The model selects an application capability and supplies its structured
arguments. The evaluated configuration exposes AppFunctions with side
effects, so whether a write runs is decided by the authorization check above.
Before dispatch, the bridge rechecks authorization and verifies the caller
identity; application providers then validate and execute the operation
through Android AppFunctions interfaces, and returned results identify the
affected objects.

\textbf{Deployment and tools.}
The agent sends model requests to a remote API. Location is sampled about once a minute and entered in the
change log after a movement of at least 100\,m. System tools expose phone
observations, task and session context, user interaction, and action
execution. Domain skills add application-specific schemas from the
intersection of their declared functions and the current capability catalog,
which keeps the model's available operations aligned with the installed
providers.

\textbf{Context and event handling.}
Beyond the event assessment of Section~\ref{sec:waking} and the task
records of Section~\ref{sec:keeping}, searchable memory supports
continuity across sessions, and the full session history remains searchable
after condensation.

\textbf{Columns of Table~\ref{tab:integration}.}
\label{app:table1-columns}
\emph{Heartbeat}: the agent wakes on a timer to check for changes.
\emph{Event monitors}: the agent registers monitors, and the OS wakes it when
a change happens. \emph{OS state}, \emph{App records}, and \emph{App
functions}: the agent reads device state and app records and calls app
functions without the screen. \emph{Permission protection}: the OS checks the
agent's calls against permissions or a policy. \emph{Privacy protection}:
private data is kept from the model. \emph{Cross-session memory}: the agent
remembers its tasks across sessions. \emph{Task routing}: each change is
routed to the task it concerns. Partial marks: AOHP buffers subscribed events
until the agent reads them, and no event wakes the agent; AOHP's heartbeat
comes from OpenClaw, the agent it runs; MobileWorld calls APIs only in its
MCP tasks; app records are limited to files or messages for MobileClaw,
PhoneHarness, and PalmClaw; AutoDroid's memory describes applications rather
than tasks.

\textbf{Relation to Android and AOHP.}
\label{app:aohp-relation}
Table~\ref{tab:aohp-relation} lists, for each requirement, the Android
mechanisms, what AOHP builds on them, and what our agent adds. Both systems
build on largely the same OS mechanisms. They differ in what the mechanisms are
tied to: AOHP ties them to the agent while it handles a request, and we tie
them to the user's task, from delegation until it closes.

\begin{table}[!htb]
  \centering
  \caption{\textbf{Android, AOHP, and our agent, by requirement.}}
  \label{tab:aohp-relation}
  \footnotesize
  \begin{tabularx}{\textwidth}{@{}l>{\raggedright\arraybackslash}p{0.2\textwidth}XX@{}}
  \toprule
  & Android & AOHP & Ours \\
  \midrule
  Proactive & Notification listeners, broadcasts, alarms & Event streams: a notification buffer and sensor streams the agent subscribes to & Monitors bound to tasks; a change log that keeps every notification, app event, and device change; event assessment that decides whether to ignore, record, or act on each change \\
  Efficient & AppFunctions, content providers, system services & System-exposed tools through API, CLI, structured UI, or GUI as fallback; skills package reusable capabilities & App functions, OS tools for calendar, contacts, messages, notes, photos, and files, and system actions, with GUI as fallback; skills load only the functions they declare \\
  Controlled & Permissions, identity, trusted confirmation & Per-operation information-flow policy, trusted vault, taint tracking & Calls sorted by declared side effect; grants issued outside the model, per task, revoked when it closes; notification redaction and on-device profile filling \\
  Persistent & Storage, keep-alive & System memory for preferences, task state, histories, and policy decisions & Task records with goal, constraints, progress, and linked app records; routing each change and message to its task; rebuilding context from the record on wake-up; closing the task, which removes its monitors and grants \\
  \bottomrule
  \end{tabularx}
\end{table}

\textbf{Device checks.}
\label{app:security-checks}\label{sec:rq-trust}
We do not ablate Controlled. Removing the checks of
Section~\ref{sec:checking} would change the success rate only when the model
makes an unauthorized call, so we test the checks directly instead. Following the form of AOHP's security evaluation, each check in
Table~\ref{tab:security-checks} runs the full code path, from the harness to
the agent application to the app. A scripted model issues the calls, so the
outcome depends only on the checks: they hold even if the model is misled, for
example by injected text, into making the call.

\begin{table}[!htb]
  \centering
  \caption{\textbf{Device checks on a real phone.}}
  \label{tab:security-checks}
  \footnotesize
  \begin{tabularx}{\textwidth}{@{}lXl@{}}
  \toprule
  Check & Expected behavior & Result \\
  \midrule
  Ordinary actions & Writing a note goes through without asking the user & Pass \\
  Sensitive actions & A tap on a payment button requires the user's trusted confirmation; after a refusal, a coordinate tap on the same button requires it again, and the order stays unpaid & Pass \\
  Unsupported access & A function outside the declared interface set is refused before it reaches the app & Pass \\
  Sensitive events & Card numbers, ID numbers, one-time codes, and passwords in notifications are redacted before they reach the model & Pass \\
  Task closing & Closing a task removes its monitors; a later matching notification wakes nothing & Pass \\
  \bottomrule
  \end{tabularx}
\end{table}

\end{document}